\documentclass[11pt]{article}
\usepackage[margin=1in]{geometry}
\usepackage{amsmath,amssymb,amsthm,booktabs,hyperref}
\usepackage[nameinlink]{cleveref}
\usepackage[draft]{fixme}
\fxsetup{theme=color,mode=multiuser,layout=inline}
\FXRegisterAuthor{ms}{aMS}{Maciej}
\newtheorem{theorem}{Theorem}
\newtheorem{lemma}{Lemma}
\newtheorem{proposition}{Proposition}
\newtheorem{corollary}{Corollary}
\newtheorem{remark}{Remark}

\usepackage[most]{tcolorbox}
\newtcolorbox{keybox}[1][]{
  enhanced, frame hidden, boxrule=0pt, arc=2pt,
  colback=black!3,
  left=10pt, right=10pt, top=6pt, bottom=6pt,
  before skip=10pt, after skip=10pt,
  #1
}

\newcommand{\E}{\mathbb E}
\newcommand{\Prob}{\mathbb P}
\newcommand{\Var}{\operatorname{Var}}
\newcommand{\ind}{\mathbf1}

\title{Leave-Window-Out: Optimal Variance and Estimation Rates for Markovian Missing Mass}
\author{Maciej Skorski\\University of Luxembourg}
\date{}
\begin{document}
\maketitle
\begin{abstract}
We study the stationary missing mass of a trajectory from a uniformly mixing Markov chain on a countable state space.
We establish an alphabet-independent variance bound of order $t_{\rm mix}/n$, with a matching worst-case lower bound.
This resolves the mixing-time dependence conjectured by Pananjady, Muthukumar and Thangaraj (JMLR, 2024), and additionally removes the logarithmic factor.
Self-bounding inequalities for the deletion sensitivity, combined with block coupling, give the variance bound, which also holds for arbitrary initial laws.
The same coverage bounds, combined with coupling across buffers, yield a leave-window-out estimator with mean-squared error of order $T_{\rm mix}/n$, without the logarithmic factor of the near-optimal WingIt guarantee, for a supplied mixing-time bound $T_{\rm mix}$.
Core comparison also gives an accuracy guarantee for estimating the missing mass outside any fixed window.
We also give an arbitrary-start version.

We show that the missing-mass variance is controlled by the \emph{coalescence time} of the chain and the \emph{deletion sensitivity} (exclusive coverage) of windows.

\end{abstract}

\section{Introduction}
\subsection{Background}
Finite samples often have incomplete coverage, particularly over large alphabets and for certain sampling schemes.
The \emph{missing mass}, the total weight of the symbols a sample has not seen,
\[
M=\sum_x\pi(x)\ind\{x\text{ unseen}\},
\]
goes back to Good and Turing~\cite{Good}, and is used in language modeling~\cite{McAllesterOrtiz,WingIt}, in competitive distribution estimation~\cite{OrlitskySuresh}, and for the rate of hallucination in language models~\cite{KalaiVempala}.
For independent samples, its concentration~\cite{McAllesterOrtiz,BerendKontorovich,BenHamou,Skorski20} and variance~\cite{Skorski21} are well understood.
Under temporal dependence, general concentration tools for Markov chains~\cite{Paulin} depend on the mixing time but not on the missing-mass structure, while the missing mass requires alphabet-independent bounds~\cite{WingIt,Sticky}.
Its variance describes fluctuations of the target itself; estimating that target requires an additional calibration argument.

Optimal rates for the missing mass and for its mean-squared estimation under Markov sampling are not known.
WingIt~\cite{WingIt} is near-optimal: its estimator has risk $\widetilde O(T_{\rm mix}/n)$, optimal up to a logarithmic factor, and its variance bound is quadratic in the mixing time, with linear dependence conjectured.

\subsection{Contributions}

We close this gap with one tool: \emph{self-bounding inequalities} for the deletion sensitivity of the missing mass, that is, the mass which a set of observations covers exclusively, combined with coupling of the chain (coalescing for the variance, across buffers for estimation).
It delivers three results, discussed in turn: a log-free variance bound that settles the conjecture of~\cite{WingIt}; an accuracy guarantee for estimating the missing mass outside any fixed window; and a leave-window-out estimator whose mean-squared error $T_{\rm mix}/n$ removes the logarithmic gap of~\cite{WingIt}.

\paragraph{Deletion sensitivity and exclusive coverage.}
How much can a set $W$ of observations influence the missing mass?
We measure it by the \emph{deletion sensitivity}
\[
C(W):=M_{-W}-M\ \ge0,
\]
where $M_{-W}$ is the missing mass after deleting the positions $W$.
Operationally, $C(W)$ is the mass of the states seen within $W$ and nowhere else, so we call it the \emph{exclusive coverage}.
The variance of the missing mass that we aim to control decomposes, by martingale techniques, into squared influences of windows of observations.
Bounding it therefore needs two things: how large each influence is (second moments of $C(W)$) and how much the influences of different windows overlap, since they draw on the same mass.
Our \Cref{lem:excl-cov} provides both: stochastic second-moment control under Markov sampling, and \emph{self-bounding inequalities} for the overlap.

\paragraph{Variance bound by deletion sensitivity and coalescence.}
We show that the missing-mass variance is controlled by the chain's
\emph{coalescence time} and \emph{deletion sensitivity}.
For the sample partitioned into consecutive blocks $T_i$, write $C(W)$ for the
exclusive coverage of $W\subset\cup_iT_i$, as above.
For any positive weights $a(\cdot)$, the variance bound reads
\begin{keybox}
\[
\Var(M)\le
\left(\sup_{x,y}\E_{x,y}a(\tau^{\rm merge}_{x,y})\right)
\sum_j
\sum_{\substack{k\ge2\\ W=T[j:j+k-1]}}
\frac{\E\,C(W)^2}{a(k)}.
\]
\end{keybox}
Here $W=T[j:j+k-1]$ is the window of $k$ consecutive blocks
starting at $j$, and the coalescence time $\tau^{\rm merge}_{x,y}$ counts
distinct blocks until they agree permanently between two coupled chain copies
started at blocks $x,y$.
The reason behind both ingredients is intuitive:
resampling a block disturbs the trajectory only until the chains coalesce, and the impact on $M_n$ is limited to the samples seen
exclusively within that window.
Fast coalescence keeps the influence local, while exclusive-coverage bounds control its magnitude.

For stationary samples, a coverage second-moment bound controls
the window terms. Choosing blocks of length proportional to the mixing time
and a suitable coupling---Griffeath's maximal coupling or our
elementary block construction---gives geometric coalescence tails.
With suitable weights, the resulting corollary yields
\begin{keybox}
\[
\Var(M_n)\lesssim\min\{1,t_{\rm mix}/n\}.
\]
\end{keybox}

This resolves the variance conjecture of~\cite[Section~4.2]{WingIt} and removes its logarithmic factor.
Here $\bar t\le2t_{\rm mix}$ is the pairwise mixing scale, and any better bound on the coalescence time improves the rate.

\paragraph{MSE-optimal estimator.}
In practice the stationary weights are unknown and must be estimated from the same data that defines the missing states.
Holding out a window $W$ separates these roles:
its central observations estimate the mass of the states missing from the exterior,
and the exterior determines which states are missing.
This gives a computable estimate $\widehat M_{-W}$ of $M_{-W}$, the missing mass after deleting $W$.
Core comparison shows that, for every fixed window with core of length $m$ and buffers of length $g$, this estimate is nearly unbiased (bias $\lesssim d(g)$) and its error adapts to the target:
\begin{keybox}
\begin{equation}\label{eq:window-informal}
\E\bigl(\widehat M_{-W}-M_{-W}\bigr)^2\lesssim\frac{T_{\rm mix}}m\,\E M_{-W}+d(g).
\end{equation}
\end{keybox}
Averaging over $b$ disjoint windows, $Z:=\operatorname*{avg}_W\widehat M_{-W}$, gives a \emph{leave-window-out} Good--Turing estimate (for one-observation windows, the classical fraction of singletons).
The window bound is the technical step.
Together with the coverage bounds, which control the overlap of windows and the target discrepancy $M_{-W}-M_n$ (at most $1/b$ on average), it yields
\begin{keybox}
\begin{equation}\label{eq:mse-informal}
\E(Z-M)^2\ \lesssim\ \frac{T_{\rm mix}}{bm}+d(g)+\frac1{b^2}\ \asymp\ \frac{T_{\rm mix}}n
\qquad\text{for a suitable choice of } b,m,g.
\end{equation}
\end{keybox}
The first two terms are the estimation error and the last is the squared target discrepancy.
A suitable choice is $b\asymp\sqrt{n/T_{\rm mix}}$, $bm\asymp n$ and $g\gtrsim T_{\rm mix}\log(n/T_{\rm mix})$, given a supplied mixing-time bound.
The window is removed from the reference sample, but retained as evidence for its missing mass.
The rate has no logarithmic factor, unlike the $\widetilde O(T_{\rm mix}/n)$ risk of~\cite{WingIt}, and matches the lower bound of~\cite{Sticky,WingIt} in its stated range.
Compared to WingIt, this estimator is simpler: it avoids overlaps.

\paragraph{Shared machinery.}
Both proofs use coupling and the sensitivity of missing mass to deletion.
For variance, coupling confines a resampling change to a window, and the second-moment coverage bound controls its effect (its $1/n$ factor comes from summing last-visit probabilities).
For estimation, coupling across the buffers justifies scoring the exterior's missing states on the core.
The overlap bound controls the change in target, and the pairwise coverage bound controls the additional missing mass introduced when two scores are compared on a common reference sample, which gives the $1/b$ gain in the cross terms.

\section{Preliminaries}
\subsection{Notation and assumptions}\label{sec:notation}
Let $P$ be a transition matrix on a countable space $\Omega$ with invariant probability $\pi$.
For the sample $X_0,\ldots,X_{n-1}$, define
\begin{align}\label{eq:miss-mass}
M_n=\sum_{x\in\Omega}\pi(x)\ind\{x\notin\{X_0,\ldots,X_{n-1}\}\}.
\end{align}
Write $[n]:=\{0,\ldots,n-1\}$ for the positions, and let $X_J=\{X_{j}: j\in J\}$ denote the subset of samples indexed by $J\subseteq[n]$.
For a set $W$ of positions, $M_{-W}$ denotes the missing mass after deleting the observations in $W$.
For a window $W$ with central observations $K\subseteq W$, let $\widehat M_{-W}:=\frac1{|K|}\sum_{i\in K}\ind\{X_i\notin X_{[n]\setminus W}\}$.

The notation $\lesssim$ hides a universal constant.
Initialization assumptions are stated separately in each result.
\paragraph{Mixing and coalescence.}
Let
\[
d(s):=\sup_x\|P^s(x,\cdot)-\pi\|_{\rm TV},
\qquad
\bar d(s):=\sup_{x,y}\|P^s(x,\cdot)-P^s(y,\cdot)\|_{\rm TV},
\]
and $t_{\rm mix}:=\min\{t\ge1:d(t)\le1/4\}$.
Since $d\le\bar d\le2d$ and $\bar d$ is nonincreasing and
submultiplicative~\cite[Ch.~4]{LPW}, the pairwise mixing scale
\[
\bar t:=\min\{t\ge1:\bar d(t)\le1/4\}
\]
satisfies $t_{\rm mix}\le\bar t\le2t_{\rm mix}$.
A supplied mixing-time bound is an integer $T_{\rm mix}\ge1$
with $d(T_{\rm mix})\le1/4$.

A \emph{coalescing coupling} from $x,y$ consists of two copies
$(Z_t),(Z'_t)$ of the chain, started at $x,y$, that move together
once they meet.
Fix such a coupling for each pair $x,y$.
For a block length $\ell$, define its \emph{coalescence length}
\[
\tau^{\rm merge}_{x,y}
:=\inf\{k\ge2:Z_{(k-1)\ell}=Z'_{(k-1)\ell}\}.
\]
This counts the affected blocks, including the current block,
and is enlarged to at least two.
Its dependence on $\ell$ and the chosen couplings is implicit.
\section{Results}

\subsection{Deletion Sensitivity and Exclusive Coverage}

Fix a sample $X_0,\ldots,X_{n-1}$.
The \emph{deletion sensitivity} of the missing mass is
\begin{align}\label{eq:miss_mass-coverage}
C(W):=M_{-W}-M_n\ \ge0,
\end{align}
where $M_{-W}$ is the missing mass after deleting the positions $W\subseteq[n]$.
It is the mass seen only at the positions $W$, the \emph{exclusive coverage} of $W$:
\begin{align}\label{eq:excl-cov}
C(W)=\sum_x\pi(x)\ind\{x\in X_W,\ x\notin X_{[n]\setminus W}\}.
\end{align}
\begin{figure}
\includegraphics[width=0.95\linewidth]{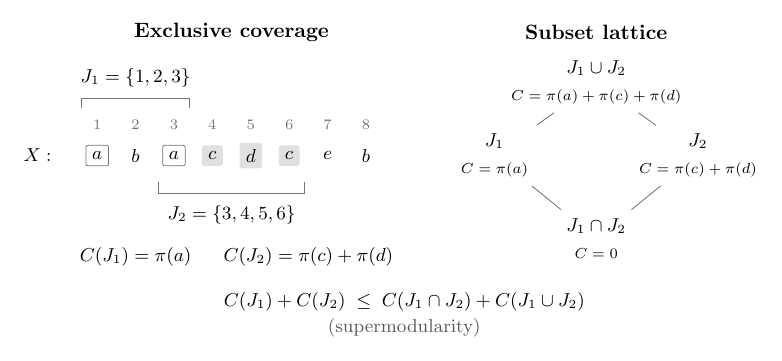}
\caption{Exclusive coverage for the sample $a\,b\,a\,c\,d\,c\,e\,b$. $C(W)$ is the mass of the states seen only inside $W$: $C(W_1)=\pi(a)$ since $b$ also occurs outside $W_1$, and $C(W_2)=\pi(c)+\pi(d)$. The subset lattice illustrates supermodularity.}\label{fig:excl-cov}
\end{figure}

Call a family $W_1,W_2,\ldots\subseteq[n]$ \emph{$\kappa$-overlapping} if no position lies in more than $\kappa$ of its sets.
The result below gives lattice-type, overlap (self-bounding) and second-moment bounds for $C$.

\begin{theorem}[Exclusive coverage bounds]\label{lem:excl-cov}
For every sample $X_0,\ldots,X_{n-1}$ the following hold;
\begin{enumerate}
\item \textbf{Lattice structure.}
The function $W\mapsto C(W)$ is increasing and supermodular:
\[
C(A)+C(B)\le C(A\cap B)+C(A\cup B).
\]

\item \textbf{Overlap bounds.}
If no index lies in more than $\kappa$ of the sets $W_s$, then
\[
\sum_sC(W_s)\le\kappa\,C([n]).
\]

\item \textbf{Pairwise increments.}
For disjoint sets $I_1,\ldots,I_b\subseteq[n]$ with $b\ge3$,
\[
\sum_{i\ne j}\bigl(C(I_i\cup I_j)-C(I_i)\bigr)\le(b-1)\,C([n]).
\]
\end{enumerate}
If moreover $X_0,\ldots,X_{n-1}$ is a stationary Markov chain with invariant law $\pi$, then:
\begin{enumerate}
\setcounter{enumi}{3}
\item \textbf{Second-moment budget.}
For deterministic intervals $W_1,W_2,\ldots$ of length at most $r\le n$,
\[
\sum_s\E\,C(W_s)^2\le\kappa\min\Bigl\{1,\;2\sum_{d=0}^{r-1}\frac1{n-d}\Bigr\}\le c_*\frac{\kappa r}{n},
\qquad c_*:=\frac1{1-e^{-1/2}}<2.55 .
\]
\end{enumerate}
\end{theorem}

The proof is given in \Cref{proof:excl-cov}.

\subsection{Sharp variance bound}\label{sec:uniform-variance}

Here we control the fluctuations of $M_n$ around its mean.
The variance decomposes into influences of windows of $k$ consecutive blocks:
coalescence bounds how long a resampling change persists, and exclusive coverage how much it moves $M_n$.
The general bound below accepts any coalescence tail.
With blocks of length proportional to $\bar t$, it gives order $\bar t/n$ for every initial law, with no logarithm and no dependence on the alphabet size, and a matching lower bound shows worst-case optimality.
Throughout, $L:=\bar t\le2t_{\rm mix}$ is the coupling time of \Cref{sec:notation}.

\begin{theorem}[Missing-mass variance by coalescence moments]
\label{prop:variance_bound}
Fix coalescing couplings of the block chain from every pair of starting blocks $x,y$,
and let $\tau^{\rm merge}_{x,y}$ be their merge times as above.
For any positive weights $a(\cdot)$,
\[
\Var(M_n)\le
\left(\sup_{x,y}\E\,a(\tau^{\rm merge}_{x,y})\right)
\sum_{k\ge2}\frac1{a(k)}
\sum_j\E\,C(T_{j:j+k-1})^2.
\]
If the sample is stationary, then
\[
\Var(M_n)\le
\min\left\{\frac14,\;
c_*\frac{\ell}{n}
\left(\sup_{x,y}\E\,a(\tau^{\rm merge}_{x,y})\right)
\sum_{k\ge2}\frac{k^2}{a(k)}\right\}.
\]
\end{theorem}

The proof is given in \Cref{proof:variance_bound}.

\begin{corollary}[Log-free variance, stationary start]\label{thm:logfree}
Let $X$ be a chain on a countable state space with invariant law $\pi$ and $X_0\sim\pi$, and let $\bar t<\infty$ (for instance $t_{\rm mix}<\infty$).
Then
\[
 \operatorname{Var}(M_n)\lesssim\min\{1,\bar t/n\}\ \lesssim\ \min\{1,t_{\rm mix}/n\}.
\]
\end{corollary}

\begin{remark}
The proof gives an explicit constant, e.g.\ $\Var(M_n)\le50\,\bar t/n$; see \Cref{app:consts}.
\end{remark}

To our knowledge, this is the first alphabet-independent bound $\Var(M_n)\lesssim t_{\rm mix}/n$ for uniformly mixing Markov chains.
It resolves the conjecture in \cite[Section~4.2]{WingIt} and additionally removes the logarithmic factor.

The stationary variance bound also controls arbitrary initial laws, because the mass contributed exclusively by an initial coupling interval has a small expectation.

\begin{corollary}[Log-free variance, arbitrary start]\label{cor:logfree-arbitrary}
Let $P$ have invariant probability $\pi$ on a countable state space and finite uniform mixing time $t_{\rm mix}$ as in \Cref{thm:logfree}.
For every initial law $\mu$,
\[
 \operatorname{Var}_\mu(M_n)\lesssim\min\{1,t_{\rm mix}/n\}.
\]
\end{corollary}

The proof is given in \Cref{proof:logfree-arbitrary}; an explicit constant, e.g.\ $\Var_\mu(M_n)\le92\,\bar t/n$, is in \Cref{app:consts}.

\subsection{Sharp estimation rate}\label{sec:estimation}

Here we estimate $M_n$ itself.
For a window $W$, $\widehat M_{-W}$ is the fraction of its central observations whose state does not occur outside $W$, and $Z$ averages $\widehat M_{-W}$ over disjoint windows.
Core comparison shows $\widehat M_{-W}\approx M_{-W}=M_n+C(W)$ despite temporal dependence, and the coverage bounds keep the target discrepancy below $1/b$ on average.
With $b\asymp\sqrt{n/T_{\rm mix}}$ windows the MSE is of order $T_{\rm mix}/n$, optimal in order, for every initial law after a burn-in.
WingIt~\cite{WingIt} scores each observed position by testing it against the sample with a window around it removed.

\begin{theorem}[Estimating the missing mass outside a window]\label{thm:window-estimate}
Let $X_0,\ldots,X_{n-1}$ be stationary with $d(T_{\rm mix})\le1/4$, and let $W$ be a fixed window of consecutive positions with a core of length $m\ge1$ and buffers of length $g$ on both sides.
Then
\[
\bigl|\E\widehat M_{-W}-\E M_{-W}\bigr|\le6d(g),\qquad
\E\bigl(\widehat M_{-W}-M_{-W}\bigr)^2\le\frac{4T_{\rm mix}}m\,\E M_{-W}+3d(g).
\]
\end{theorem}

\begin{proof}
Let $S$ be the set of states that do not occur outside $W$.
It is measurable outside $W$ and $\pi(S)=M_{-W}$, while $\widehat M_{-W}-M_{-W}=E_W(S)$ in the notation of \Cref{lem:core-comparison}.
Apply its first two bounds, with $u=1$ and $A=S$.
\end{proof}

A single window gives only $\E(\widehat M_{-W}-M_n)^2\lesssim T_{\rm mix}/m+w/n$, which is of order $\sqrt{T_{\rm mix}/n}$ after optimizing $w$, since $M_{-W}=M_n+C(W)$ and $\E\,C(W)^2\lesssim w/n$.
Averaging over $b\asymp\sqrt{n/T_{\rm mix}}$ windows is what reaches the rate $T_{\rm mix}/n$.

\begin{theorem}[Block estimation]\label{prop:sharp-block}
Let $X_0,\ldots,X_{n-1}$ be stationary with invariant law $\pi$
and $d(T_{\rm mix})\le1/4$.
Choose $b\ge3$ consecutive blocks $I_j$ of length $w$ within
the sample, with central cores $C_j$ of length $m=w-2g\ge1$.
Define
\[
Z:=\frac1b\sum_{j=1}^b\widehat M_{-I_j},
\]
where $\widehat M_{-I_j}$ uses the central observations $C_j$.
Then
\[
\E(Z-M_n)^2
\lesssim
\frac{T_{\rm mix}}{bm}+d(g)+\frac1{b^2}.
\]
\end{theorem}

\begin{corollary}[Optimal MSE rate]\label{cor:optimal-mse}
Put $r=n/T_{\rm mix}$.
If $r$ is below an absolute constant, output $\widehat M_n=1/2$.
Otherwise, use $Z$ with $b\asymp\sqrt r$ blocks of length $w\asymp n/b$ starting at time zero, and buffers $g\asymp w$.
Then
\[
\E(\widehat M_n-M_n)^2
\lesssim\min\{1,T_{\rm mix}/n\}.
\]
In particular, taking $T_{\rm mix}=t_{\rm mix}$ gives
the rate $\min\{1,t_{\rm mix}/n\}$.
\end{corollary}

The proof appears in \Cref{proof:optimal-mse}.

\begin{theorem}[Estimation from any initial law]\label{thm:estimator-unified}
Let $P$ have an invariant probability $\pi$ on a countable space, let $T_{\rm mix}\ge1$ be an integer with $d(T_{\rm mix})\le1/4$, and put $r=n/T_{\rm mix}$.
If $r$ is below an absolute constant, output $1/2$.
Otherwise place $b\asymp\sqrt r$ blocks of length $w\asymp n/b$ consecutively after a burn-in of $O(T_{\rm mix})$ observations, which serve only as references, with buffers $g\asymp T_{\rm mix}\log r$, and output the estimate $Z$ of \Cref{prop:sharp-block}.
Then for every initial law $\mu$ the estimator $\widehat M$ satisfies $\E_\mu(\widehat M-M_n)^2\lesssim\min\{1,T_{\rm mix}/n\}$.
The explicit parameters and constant are in \Cref{app:consts}.
\end{theorem}

\paragraph{Proof technique.}
Couple the chain with a stationary copy by successive maximal couplings of $P^{2T_{\rm mix}}$; after the burn-in, a block is bad only if coalescence takes $K\ge6$ steps.
On good blocks the cores coincide, leaving an exclusive-coverage remainder of mass at most $1/b$ and a signed core score controlled by \Cref{lem:core-comparison} and \Cref{lem:last-visit-mass}; the stationary error is \Cref{prop:sharp-block}.
Since $b\asymp\sqrt{n/T_{\rm mix}}$, $g\asymp T_{\rm mix}\log(n/T_{\rm mix})$ and $bm\asymp n$, every term is $\lesssim T_{\rm mix}/n$; the full proof, with the explicit constant, is in \Cref{app:proofs5}.
With the $\Omega(T_{\rm mix}/n)$ lower bound of~\cite{Sticky,WingIt}, valid for $n\ge2T_{\rm mix}\log n$, this is minimax-optimal in order in that range for every initial law; the parameters are deterministic and $T_{\rm mix}$ is supplied.

\section{Proofs}

\subsection{Return tails and last-visit mass}

\begin{lemma}[Return tails and last-visit mass]\label{lem:last-visit-mass}
Let $X$ have invariant probability $\pi$ on a countable space (no irreducibility or recurrence is assumed), and put
$q_r(x)=\pi(x)\Prob_x(\tau_x^+>r)$, where $\tau_x^+=\inf\{t\ge1:X_t=x\}$.
Then $q_r(x)$ is nonincreasing and $\sum_{r\ge0}q_r(x)\le1$.
Consequently, for any initial law $\mu$ and $0\le t<n$,
\[
 \E_\mu\left[\pi(X_t)\ind\{X_s\ne X_t\text{ for }t<s<n\}\right]
 \le\frac1{n-t}.
\]
\end{lemma}

\begin{proof}[Proof of \Cref{lem:last-visit-mass}]
Fix $x$ and $N\ge0$, and start the chain from $\pi$.
The events $E_t=\{X_t=x,\ X_s\ne x\text{ for }t<s\le N\}$, $0\le t\le N$, say that the last visit to $x$ in $[0,N]$ occurs at time $t$; they are disjoint.
By stationarity and the Markov property, $\Prob(E_t)=\pi(x)\Prob_x(\tau_x^+>N-t)=q_{N-t}(x)$.
Hence $\sum_{r=0}^Nq_r(x)\le1$ for every $N$, and since $q_r(x)$ is nonincreasing, $(r+1)q_r(x)\le\sum_{i\le r}q_i(x)\le1$.
Conditioning at time $t$ bounds the displayed expectation by
$\sum_x\Prob_\mu(X_t=x)q_{n-1-t}(x)\le1/(n-t)$.
\end{proof}

\subsection{Proof of \Cref{lem:excl-cov}}\label{proof:excl-cov}

Write $P_x=\{t:X_t=x\}$ for the positions of $x$, so that
$C(W)=\sum_x\pi(x)\,g_x(W)$ with $g_x(W)=\ind\{\emptyset\ne P_x\subseteq W\}$
and $C([n])=\sum_{x\text{ seen}}\pi(x)$.
Items 1--3 hold for any nonnegative weights.

\emph{Item 1.}
If $W\subseteq W'$ then $g_x(W)\le g_x(W')$, so $C$ is increasing.
For supermodularity it suffices to show $g_x(A)+g_x(B)\le g_x(A\cap B)+g_x(A\cup B)$ for each $x$.
If $g_x(A)=g_x(B)=1$, then $\emptyset\ne P_x\subseteq A\cap B$, and both terms on the right equal $1$.
If exactly one of them equals $1$, say $g_x(A)=1$, then $P_x\subseteq A\cup B$ and the right side is at least $1$.
Otherwise the left side is $0$.

\emph{Item 2.}
For each seen $x$ fix one position $t_x\in P_x$.
If $g_x(W_s)=1$ then $t_x\in W_s$, so $x$ is counted by at most $\kappa$ of the sets.
Hence $\sum_sC(W_s)=\sum_x\pi(x)\sum_sg_x(W_s)\le\kappa\sum_{x\text{ seen}}\pi(x)=\kappa\,C([n])$.

\emph{Item 3.}
Fix a seen state $x$ and let $c_x=\sum_{i\ne j}\bigl(g_x(I_i\cup I_j)-g_x(I_i)\bigr)$.
Since the $I_i$ are disjoint and $P_x\ne\emptyset$, there are three cases.
\begin{itemize}
\item If $P_x\subseteq I_i$ for some $i$, the pairs $(j,i)$ with $j\ne i$ each contribute $1$ and all other pairs contribute $0$, so $c_x=b-1$.
\item If $P_x$ meets exactly two sets $I_i,I_j$ and lies in their union, the pairs $(i,j)$ and $(j,i)$ each contribute $1$ and all others $0$, so $c_x=2$.
\item Otherwise, $P_x$ meets at least three of the sets or leaves their union, and every indicator vanishes, so $c_x=0$.
\end{itemize}
Since $b\ge3$ we have $c_x\le b-1$, and summing with weights $\pi(x)$ over seen $x$ gives the claim.

\emph{Item 4.}
Since $C(W)\le1$, item~2 gives $\sum_s\E\,C(W_s)^2\le\sum_s\E\,C(W_s)\le\kappa$.
For the second bound, let $f(x)=\min P_x$ and $\lambda(x)=\max P_x$ be the first and last visits.
If $P_x,P_y\subseteq W$ for an interval $W$, then $f(x)\le\lambda(y)$ or $f(y)\le\lambda(x)$, since otherwise $f(x)>\lambda(y)\ge f(y)>\lambda(x)\ge f(x)$.
In either case the two times lie in $W$, so they differ by at most $r-1$, and they lie together in at most $\kappa$ of the intervals.
Expanding $C(W_s)^2$ and using the symmetry in $x,y$,
\[
\sum_s\E\,C(W_s)^2\le2\kappa\sum_{d=0}^{r-1}\sum_{t=0}^{n-1-d}\sum_{x,y}\pi(x)\pi(y)\,\Prob\{f(x)=t,\ \lambda(y)=t+d\}.
\]
Put
$a_t(x)=\Prob\{X_t=x,\ X_0,\dots,X_{t-1}\ne x\}$ and $b_t(x)=\Prob\{X_0=x,\ X_1,\dots,X_t\ne x\}$.
Then $b_t(x)$ decreases in $t$ by inclusion.
Stationarity gives $a_{t+1}(x)\le\Prob\{X_{t+1}=x,\ X_1,\dots,X_t\ne x\}=a_t(x)$.
The first-visit events are disjoint, so $\sum_{t\le N}a_t(x)\le1$.
By stationarity $b_t(x)$ is the probability that the last visit to $x$ in $[0,N]$ is at time $N-t$, and these events are disjoint, so $\sum_{t\le N}b_t(x)\le1$.

Fix $d$ and put $N=n-1-d$.
The Markov property and stationarity give
$\pi(x)\pi(y)\Prob\{f(x)=t,\lambda(y)=t+d\}=\pi(x)\,a_t(x)\,P^d(x,y)\,b_{N-t}(y)$.
Here $a_t(x)$ decreases and $b_{N-t}(y)$ increases in $t$, so Chebyshev's sum inequality gives
\[
\sum_{t=0}^Na_t(x)\,b_{N-t}(y)\le\frac{\bigl(\sum_ta_t(x)\bigr)\bigl(\sum_tb_t(y)\bigr)}{N+1}\le\frac1{n-d}.
\]
Summing against $\pi(x)P^d(x,y)$, which has total mass $1$, yields
$\sum_s\E\,C(W_s)^2\le2\kappa\sum_{d=0}^{r-1}\frac1{n-d}$.
Together with the first bound this gives the minimum in the statement.
For $u=r/n<1$, $\frac1{n-d}\le\int_{n-d-1}^{n-d}\frac{dx}x$ gives $\sum_{d<r}\frac1{n-d}\le-\log(1-u)$.
The function $-\log(1-u)/u$ increases, and $-2\log(1-u_0)=1$ at $u_0=1-e^{-1/2}=1/c_*$.
So $\min\{1,-2\log(1-u)\}\le u/u_0=c_*u$, using the logarithm below $u_0$ and the cap $1$ above.
For $r=n$, the bound $\kappa\le c_*\kappa$ applies.

\subsection{Proof of \Cref{prop:variance_bound}}\label{proof:variance_bound}
Partition $[n]$ into consecutive time blocks $T_i$ of length $\ell$, with a possibly shorter final block, and write $B_i=X_{T_i}$.
Let
\[
T_{j:j+k-1}:=\bigcup_{i=j}^{j+k-1}T_i ,
\]
where blocks beyond the sample endpoint are empty.
For the given sample, $M_{-W}$ and $C(W)$ denote the missing mass after deleting $W$ and its exclusive coverage.
For a coupled sample the corresponding quantities are $M'_{-W}$ and $C'(W)$.

\begin{proof}
\emph{Step 1 (Doob decomposition).} By the martingale decomposition,
\begin{equation}
\Var M_n=\sum_j\Var\bigl(\E[M_n\mid B_{\le j}]-\E[M_n\mid B_{<j}]\bigr).
\end{equation}

\emph{Step 2 (two samples by symmetrization).}
Regard $(B_i)_i$ as a Markov chain of sample blocks, with the last block completed.
Construct a coupled copy $(B'_i)_i$ with $B'_i=B_i$ for $i<j$,
and draw $B'_j$ from the law of $B_j\mid B_{<j}$, conditionally independent of $(B_j,B_{>j})$.
Couple the continuations $(B_i)_{i>j}$ and $(B'_i)_{i>j}$ by the chosen coupling of the block chain started from $B_j,B'_j$.
Write $X^{(j)}$ for the trajectory obtained by concatenating the blocks $B'_i$, and $\E_j:=\E[\,\cdot\mid B_{<j},B_j,B'_j]$.
The coupling preserves each continuation's conditional law: given $(B_{<j},B_j,B'_j)$, the blocks $(B_i)_{i>j}$ form the chain started from $B_j$, and $(B'_i)_{i>j}$ the chain started from $B'_j$.
Hence $\E_jM_n=\E[M_n\mid B_{\le j}]$ depends only on $(B_{<j},B_j)$, its primed counterpart $\E_jM'_n$ only on $(B_{<j},B'_j)$, and the two are conditionally i.i.d.\ given $B_{<j}$.
By $\Var Y=\frac12\E(Y-Y')^2$ for i.i.d.\ $Y,Y'$, applied conditionally on $B_{<j}$ to $Y=\E_jM_n$ and $Y'=\E_jM'_n$,
\begin{equation}\label{eq:var-coupling}
\Var\bigl(\E[M_n\mid B_{\le j}]-\E[M_n\mid B_{<j}]\bigr)=\frac12\E\bigl[(\E_j[M_n-M'_n])^2\bigr].
\end{equation}

\emph{Step 3 (coalescence).}
Let $\tau_j=\tau^{\rm merge}_{B_j,B'_j}$ be the merge time of this coupling and put $W_j=T_{j:j+\tau_j-1}$.
The samples agree outside $W_j$, so $M([n]\setminus W_j)=M'([n]\setminus W_j)$,
and by \eqref{eq:miss_mass-coverage},
\[
M_n-M'_n=C'(W_j)-C(W_j).
\]
Steps 1--2 therefore give
\[
\Var M_n
=\frac12\sum_j
\E\left[\left(\E_j[C'(W_j)-C(W_j)]\right)^2\right].
\]
Since $C,C'\ge0$, we obtain
\begin{equation}\label{eq:var-D}
\Var M_n\le\frac12\sum_j
\left\{
\E[(\E_jC(W_j))^2]
+\E[(\E_jC'(W_j))^2]
\right\}.
\end{equation}
The windows are random and sample-dependent; the next step reduces these to coverage over deterministic windows.

\emph{Step 4 (reduction to fixed-window coverage).}
Weighted Cauchy--Schwarz, then splitting on $\{\tau_j=k\}$ and dropping the indicators, gives
\[
(\E_jC(W_j))^2\le\E_ja(\tau_j)\sum_{k\ge2}\frac{\E_jC(T_{j:j+k-1})^2}{a(k)} .
\]
Since $B_j,B'_j$ are fixed under $\E_j$, we have $\E_ja(\tau_j)\le\sup_{b,b'}\E\,a(\tau^{\rm merge}_{b,b'})$.
The same holds for $C'$ with the same $\tau_j,W_j$.
Taking expectations in \eqref{eq:var-D}, and using that $X^{(j)}$ has the law of $X$, gives the first bound.
For stationary samples, the coverage budget gives
$\sum_j\E\,C(T_{j:j+k-1})^2\le c_*k\min\{k\ell,n\}/n\le c_*k^2\ell/n$, which gives the second.

\emph{Step 5 (endpoint coupling).}
Put $\delta=\bar d(\ell)$.
From starting blocks $x,y$, couple the last states of successive blocks maximally given the previous last states, fill the interiors by Markov bridges, and let the chains move together once the last states of a block agree.
Each attempt fails with conditional probability at most $\delta$, whatever the past, and the first block always counts as affected. Hence
\[
\Prob(\tau^{\rm merge}_{x,y}\ge k)\le\delta^{k-2},\qquad k\ge2 .
\]
For nondecreasing $a$, the tail-sum identity gives
\[
\sup_{x,y}\E\,a(\tau^{\rm merge}_{x,y})\le\sum_{k\ge2}a(k)(1-\delta)\delta^{k-2}.
\]
\end{proof}

\begin{remark}
Griffeath's maximal coupling~\cite{Griffeath} is also a coalescing coupling, and gives the sharper tail $\Prob(\tau^{\rm merge}_{x,y}\ge k)\le\bar d((k-2)\ell)\le\delta^{k-2}$, which for a given chain can be much smaller.
\end{remark}

\begin{proof}[Proof of \Cref{thm:logfree}]
Take $\ell=2\bar t$, so $\bar d(\ell)\le\bar d(\bar t)^2\le\frac1{16}$.
For fixed $k$ the windows $T_{j:j+k-1}$ are intervals of length at most $r=\min\{k\ell,n\}$, and no index lies in more than $k$ of them.
Item~4 of \Cref{lem:excl-cov} with $\kappa=k$ gives
\[
\sum_j\E\,C(T_{j:j+k-1})^2\le c_*\frac{k\min\{k\ell,n\}}{n}\le c_*\frac{k^2\ell}{n}.
\]
Take the weights $a(k)=4^k$.
Since $\delta=\bar d(\ell)\le\frac1{16}$, both $\sup_{x,y}\E\,a(\tau^{\rm merge}_{x,y})$ and $\sum_{k\ge2}k^2/a(k)$ are absolute constants (\Cref{app:consts}), so \Cref{prop:variance_bound} gives $\Var(M_n)\lesssim c_*\ell/n\lesssim\bar t/n$.
Together with $\Var(M_n)\le1/4$ this is the claim.
\end{proof}

\subsection{Proof of \Cref{cor:logfree-arbitrary}}\label{proof:logfree-arbitrary}

\begin{proof}[Proof of \Cref{cor:logfree-arbitrary}]
Set $L=\bar t$, so $\bar d(L)\le1/4$.
\emph{Coupling.}
Let $Y$ be stationary and $U$ an independent source of randomness.
Put $X_0\sim\mu$, drawn from $U$ independently of $Y$.
For $k\ge1$, if $X_{(k-1)L}=Y_{(k-1)L}$ set $X=Y$ afterwards; otherwise draw $X_{kL}$ from the conditional law of the first coordinate, given $Y_{kL}$, of a maximal coupling of $P^L(X_{(k-1)L},\cdot)$ and $P^L(Y_{(k-1)L},\cdot)$, and fill the interior by the bridge kernel using $U$.
Then:
(C1) $X$ is the chain $(P,\mu)$, and given the joint past at a multiple of $L$ each future is the chain from its current state;
(C2) with $K\ge1$ the first $k$ such that $X_{kL}=Y_{kL}$, $X_t=Y_t$ for $t\ge KL$ and $\Prob(K>j)\le4^{-j}$;
(C3) on $\{K\le k\}$, $X_{[0,KL)}$ is a function of $(Y_{[0,kL]},U)$.

\emph{Last visits.}
Set $A_j(X)=\sum_{t=(j-1)L}^{jL-1}\pi(X_t)\ind\{X_s\ne X_t\text{ for }t<s<n\}$, and likewise for $Y$.
For $n\ge2L$ put $h=\lfloor n/(2L)\rfloor$.
If $K\le h$, any state contributing to $M_n(X)-M_n(Y)$ has its last visit, in one of the two paths, before time $KL$, so pathwise
\[
 |M_n(X)-M_n(Y)|\le\sum_{j=1}^h\ind\{K\ge j\}\bigl(A_j(X)+A_j(Y)\bigr)+\ind\{K>h\}.
\]
The event $\{K\ge j\}$ is decided at time $(j-1)L$, so by (C1) and \Cref{lem:last-visit-mass}, since $jL\le n/2$, $\E[\ind\{K\ge j\}A_j(X)]\le4^{-(j-1)}\,2L/n$, and likewise for $Y$.
Also $n/L<2(h+1)\le4^h$, so $4^{-h}\le L/n$.
As both missing masses lie in $[0,1]$,
\[
 \E\bigl(M_n(X)-M_n(Y)\bigr)^2\le\E|M_n(X)-M_n(Y)|\le\frac{4L}n\sum_{j\ge1}4^{-(j-1)}+\frac Ln=\frac{19L}{3n},
\]
and for $n<2L$ the bound is trivial.
The centered $L^2$ triangle inequality and \Cref{thm:logfree} give
$\sqrt{\operatorname{Var}_\mu(M_n)}\le\sqrt{\operatorname{Var}_\pi(M_n)}+\sqrt{19L/(3n)}\lesssim\sqrt{\bar t/n}$; the explicit constant is in \Cref{app:consts}.
\end{proof}

\subsection{Proof of \Cref{prop:sharp-block} and \Cref{cor:optimal-mse}}\label{proof:optimal-mse}

\begin{lemma}[Core comparison]\label{lem:core-comparison}
Let $X_0,\dots,X_{n-1}$ be stationary with invariant law $\pi$, and let $b,g,w,m,I_j,C_j$ and $T_{\rm mix}$ be as in \Cref{prop:sharp-block}.
Let $A$ be a random set of states, $f$ a random function with values in $[-1,1]$, and $u$ a random variable with $|u|\le1$, all measurable outside $I_j$.
With $E_j(f)=m^{-1}\sum_{i\in C_j}(f(X_i)-\pi f)$ and $E_j(A)=E_j(\ind_A)$,
\begin{align*}
 |\E[u\,E_j(A)]|&\le6d(g),\\
 \E E_j(A)^2&\le\tfrac{4T_{\rm mix}}m\,\E[\pi(A)(1-\pi(A))]+3d(g),\\
 \E E_j(f)^2&\le\tfrac{6T_{\rm mix}}m\,\E\pi(|f|)+12d(g).
\end{align*}
In particular $\E E_j(A)^2\le\min\{T_{\rm mix}/m,\,4T_{\rm mix}\E\pi(A)/m\}+3d(g)$.
\end{lemma}

\begin{proof}
\emph{Transfer.}
Consider only the core and the observations outside $I_j$, integrating out the buffers.
Replace the core by an independent stationary path while preserving the joint law of the exterior.
This changes the joint law of $(X_{I_j^c},X_{C_j})$ by at most $3d(g)$ in total variation.
Indeed, the core is linked to the left and right exterior segments by kernels of lag $g+1$, and replacing both by stationary draws costs at most $2d(g)$ and makes the three segments independent.
The two exterior segments are within $d(m+2g+1)\le d(g)$ of independent, and restoring their original joint law costs the rest.
Every quantity below is a function of $(X_{I_j^c},X_{C_j})$, so for such a functional $F$ with values in an interval of length $\ell$,
$|\E F-\E' F|\le3d(g)\,\ell$, where $\E'$ refers to the replaced law.

\emph{Stationary core.}
Under $\E'$, conditioning on the exterior fixes $A,f,u$, and the core is stationary and independent of it, so $\E'[E_j(f)\mid X_{I_j^c}]=0$.
For fixed $f$ let $p=\pi(|f|)$.
Since $d(kT_{\rm mix})\le2^{-(k+1)}$, we have $|\mathrm{Cov}_s|\le p\min\{1,4d(s)\}$ and $\sum_{s\ge1}\min\{1,4d(s)\}\le3T_{\rm mix}-1$, so $\operatorname{Var}E_j(f)\le(6T_{\rm mix}-1)p/m$.
For $f=\ind_A$ the covariances are at most $p(1-p)\min\{1,2d(s)\}$ and $\sum_{s\ge1}\min\{1,2d(s)\}\le2T_{\rm mix}-1$, giving $(4T_{\rm mix}-1)p(1-p)/m$.
Averaging over the exterior makes $p$ random.

\emph{Conclusion.}
Transfer $uE_j(A)$ (range length $2$), $E_j(A)^2$ (range $[0,1]$) and $E_j(f)^2$ (range $[0,4]$), at costs $6d(g)$, $3d(g)$ and $12d(g)$.
The last claim follows from $p(1-p)\le\min\{p,1/4\}$.
\end{proof}

\emph{Proof of \Cref{prop:sharp-block}.}
Let $S_j$ be the states absent outside $I_j$, so that $M_{-I_j}=\pi(S_j)=M_n+C(I_j)$ and
$\widehat M_{-I_j}=\frac1m\sum_{i\in C_j}\ind\{X_i\in S_j\}$.

\emph{Decomposition.}
With $G_j:=\widehat M_{-I_j}-M_{-I_j}=E_j(S_j)$ and $\overline G:=\frac1b\sum_jG_j$,
\[
Z-M_n=\overline G+\frac1b\sum_jC(I_j),
\qquad
0\le\frac1b\sum_jC(I_j)\le\frac1b,
\]
by the exclusive-coverage overlap bound $\sum_jC(I_j)\le C([n])\le1$.

\emph{Diagonal.}
$S_j$ is measurable outside $I_j$ and $\pi(S_j)(1-\pi(S_j))\le\frac14$, so core comparison gives
$\E G_j^2\le T_{\rm mix}/m+3d(g)$.

\emph{Pairs.}
For $j\ne k$ let $S_{jk}\supseteq S_j$ be the states absent outside $I_j\cup I_k$,
and $\Delta_{jk}:=S_{jk}\setminus S_j$.
By the definition of $C$, $\pi(\Delta_{jk})=C(I_j\cup I_k)-C(I_j)$.
With $G_j^{(k)}:=E_j(S_{jk})=G_j+E_j(\Delta_{jk})$,
\[
G_jG_k
=G_j^{(k)}G_k-E_j(\Delta_{jk})G_k^{(j)}
+E_j(\Delta_{jk})E_k(\Delta_{kj}).
\]
Core comparison bounds the expectations of the first two terms
in absolute value by $6d(g)$ each, using cores $k$ and $j$,
respectively. In each case the multiplier is bounded by one,
and both the multiplier and the test set are measurable
outside the corresponding window.
For the last term, use $2uv\le u^2+v^2$ and
\[
\E E_j(A)^2\le\frac{4T_{\rm mix}}m\,\E\pi(A)+3d(g).
\]
The exclusive-coverage pair bound gives
$\sum_{j\ne k}\pi(\Delta_{jk})\le b-1$, hence
\[
\sum_{j\ne k}\E[G_jG_k]
\le15b(b-1)d(g)+\frac{4T_{\rm mix}(b-1)}m.
\]
Adding $\E G_j^2\le T_{\rm mix}/m+3d(g)$ and dividing
by $b^2$ yields
\[
\E\overline G^2
\le\frac{(5b-4)T_{\rm mix}}{b^2m}+\Bigl(15-\frac{12}b\Bigr)d(g)
\le\frac{5T_{\rm mix}}{bm}+15d(g).
\]

\emph{Finish.}
By Minkowski's inequality,
\[
\|Z-M_n\|_2
\le\sqrt{\frac{5T_{\rm mix}}{bm}+15d(g)}+\frac1b,
\]
so $\E(Z-M_n)^2\le2\bigl(\frac{5T_{\rm mix}}{bm}+15d(g)\bigr)+\frac2{b^2}$,
which proves the claim.

\emph{Proof of \Cref{cor:optimal-mse}.}
Let $r=n/T_{\rm mix}\ge64$, and take $b=\lfloor\sqrt r\rfloor$, $w=\lfloor n/b\rfloor$, $g=\lfloor w/4\rfloor$ (for $r<64$ output $1/2$).
Then $bm\asymp n$, $b^{-2}\lesssim r^{-1}$ and $g\gtrsim T_{\rm mix}\sqrt r$.
Since $d(kT_{\rm mix})\le2^{-(k+1)}$,
we get $d(g)\le2^{-g/T_{\rm mix}}\lesssim e^{-c\sqrt r}\lesssim r^{-1}$.
Hence
\[
\E(Z-M_n)^2
\lesssim\frac{T_{\rm mix}}{bm}+d(g)+b^{-2}
\lesssim\frac{T_{\rm mix}}n.
\]
For $r<64$, the constant estimate $1/2$ has squared error at most
$1/4\le16/r$.

\begin{remark}
With these parameters, $\sqrt{\Var Z}\le\sqrt{\Var M_n}+\|Z-M_n\|_2$ and the variance bound (\Cref{thm:logfree}) give $\Var Z\lesssim\min\{1,T_{\rm mix}/n\}$.
\end{remark}

\appendix
\section{Worst-case lower bound for the variance}\label{app:proofs4}

\begin{proposition}[Worst-case sharpness of variance]\label{prop:sharp-variance}
For every integer $T_{\rm mix}\ge1$ and $n\ge50T_{\rm mix}$, there is a finite stationary chain with $0.97T_{\rm mix}\le t_{\rm mix}\le T_{\rm mix}=\bar t$ such that
\[
 \operatorname{Var}(M_n)\ge\frac{T_{\rm mix}}{50n}.
\]
\end{proposition}

\paragraph{Proof technique.}
For \Cref{prop:sharp-variance}, the example is a uniform refresh chain, with refresh probability $1-4^{-1/T_{\rm mix}}$ and alphabet size proportional to $n/T_{\rm mix}$.
Conditioning on the number of refreshes reduces the proof to the variance of empty cells under independent sampling; the law of total variance and Chebyshev's inequality for the number of refreshes finish it (\Cref{app:proofs4}).
Thus the variance rate is worst-case optimal, separately from the estimator's minimax guarantee.

\begin{proof}[Proof of \Cref{prop:sharp-variance}]
\emph{Chain.} Let $\alpha=1-4^{-1/T_{\rm mix}}$. Concavity of $x\mapsto1-e^{-x}$ on $[0,\ln4]$ and $1-e^{-x}\le x$ give $\frac3{4T_{\rm mix}}\le\alpha\le\frac{\ln4}{T_{\rm mix}}$.
For an integer $K\ge2$ (fixed below) let $P=(1-\alpha)I+\alpha\pi$ with $\pi$ uniform on $[K]$; $\pi$ is invariant, and $P^t(x,\cdot)=(1-\alpha)^t\delta_x+(1-(1-\alpha)^t)\pi$.
Thus $\sup_x\|P^t(x,\cdot)-\pi\|_{\rm TV}=(1-\alpha)^t(1-\tfrac1K)=4^{-t/T_{\rm mix}}(1-\tfrac1K)$, which is $<1/4$ at $t=T_{\rm mix}$ and $>1/4$ at $t<T_{\rm mix}(1-\ln\frac K{K-1}/\ln4)$; so $0.97\,T_{\rm mix}\le t_{\rm mix}\le T_{\rm mix}$ for $K\ge25$.

\emph{Representation.} Run $X_0\sim\pi$, and at each of the $n-1$ steps replace the state, with probability $\alpha$, by a fresh $\pi$-draw.
The visited set is the set of values of $N+1$ i.i.d.\ uniform draws, where $N\sim\mathrm{Bin}(n-1,\alpha)$ is independent of the draws.
Given $N+1=m$, $M_n=Z_m/K$ with $Z_m$ the number of empty cells in $m$ uniform throws into $K$ cells.

\emph{Conditional variance.} With $q=(1-\frac1K)^m$ and $(1-\frac2K)^m=q^2\bigl(1-(K-1)^{-2}\bigr)^m$,
\begin{align*}
 \operatorname{Var} Z_m
 &=Kq(1-q)-K(K-1)q^2\bigl[1-(1-(K-1)^{-2})^m\bigr]\\
 &\ge Kq(1-h_m),\qquad h_m=q\Bigl(1+\frac m{K-1}\Bigr),
\end{align*}
using $1-(1-x)^m\le mx$. The function $(1-1/K)^{2K}$ increases for $K>1$, as follows by differentiation and $\log(1+u)\le u$.
Since $h_{m+1}/h_m=\frac{(K-1)(K+m)}{K(K+m-1)}<1$, for $K\le m\le2K$ and $K\ge20$ we get
$q\ge(\frac{19}{20})^{40}$ and $h_m\le h_K\le e^{-1}(2+\frac1{K-1})\le e^{-1}(1+\frac{20}{19})$, hence
\[
 \operatorname{Var}(M_n\mid N+1=m)=\frac{\operatorname{Var} Z_m}{K^2}\ \ge\ \frac{c_0}K,\qquad c_0=\bigl(\tfrac{19}{20}\bigr)^{40}\bigl(1-e^{-1}(1+\tfrac{20}{19})\bigr)>0.0314 .
\]

\emph{Choice of $K$, Chebyshev.} Put $\bar m=\E(N+1)=1+(n-1)\alpha$. As $n\ge50T_{\rm mix}$, $T_{\rm mix}\ge1$: $\bar m\ge1+(50T_{\rm mix}-1)\frac3{4T_{\rm mix}}\ge37.75$, and $\bar m\le1+(n-1)\frac{\ln4}{T_{\rm mix}}\le1.41\,\frac n{T_{\rm mix}}$.
Take $K=\lfloor2\bar m/3\rfloor\ge25$. Then $\bar m-K\ge\bar m/3$ and $2K-\bar m\ge\bar m/3-2=:d$, and $\operatorname{Var} N\le\bar m$, so by Chebyshev
\[
 \Prob\bigl(K\le N+1\le2K\bigr)\ \ge\ 1-\frac{\bar m}{d^2}\ \ge\ 0.66,
\]
since $\bar m/(\bar m/3-2)^2$ is decreasing in $\bar m$ and is less than $0.338$ at $\bar m=37.75$.

\emph{Conclusion.} By the law of total variance, $\operatorname{Var}(M_n)\ge\E\,\operatorname{Var}(M_n\mid N)\ge0.66\cdot\frac{0.0314}K\ge0.66\cdot0.0314\cdot\frac3{2\bar m}\ge0.022\,\frac{T_{\rm mix}}n\ge\frac{T_{\rm mix}}{50n}$.
\end{proof}

\section{Explicit constants for the estimator with arbitrary initial law}
\label{app:proofs5}

In \Cref{thm:estimator-unified} the explicit choice is: for $r<320$ output $1/2$; otherwise place the blocks after the first $12T_{\rm mix}$ observations with
\[
 b=\Bigl\lfloor\tfrac25\sqrt r\Bigr\rfloor,\quad
 w=\Bigl\lfloor\frac{n-12T_{\rm mix}}b\Bigr\rfloor,\quad
 g=T_{\rm mix}\bigl(\lceil\log_2r\rceil+2\bigr),\quad m=w-2g,
\]
and the resulting constant is $80$.

The $1/b$ term bounds the deterministic exclusive-coverage discrepancy $U-M_n$.
Choosing $b\gtrsim\sqrt{n/T_{\rm mix}}$ makes its squared contribution $O(T_{\rm mix}/n)$.
The estimator bias also includes $\E\overline G$; the core comparison gives $|\E Z-\E M_n|\le1/b+6d(g)$.
The Doob/coupling scheme of \Cref{sec:uniform-variance} does not transfer to $Z$ directly, since the core weights $\ind\{X_i\in S^{(j)}\}$ are random and depend on the exterior.

The same decomposition gives $\operatorname{Var}(Z)\le2\operatorname{Var}(M_n)+2R^2$ with $R=b^{-1}+\sqrt{5T_{\rm mix}/(bm)+15d(g)}$, so $\operatorname{Var}(Z)=O(T_{\rm mix}/n)$ by \Cref{thm:logfree}; this is not needed for the MSE bound.

The proof of \Cref{thm:estimator-unified} uses the following bound for the estimator $Z$ of \Cref{prop:sharp-block} computed from a chain with an arbitrary initial law after a burn-in prefix.

\begin{proposition}[Block estimation with a burn-in, arbitrary start]\label{prop:block-burnin}
Let $P$ have invariant law $\pi$ on a countable space, and let $T_{\rm mix}\ge1$ be an integer with $d(T_{\rm mix})\le1/4$; put $L=2T_{\rm mix}$.
Let $X_0\sim\mu$ be arbitrary, let $h_0\ge2$ be an integer, and let $b\ge3$, $g\ge1$, $w\ge2g+1$, $m=w-2g$ satisfy $h_0L+bw\le n$.
Take the blocks $I_j=[a_j,a_j+w)$, $a_j=h_0L+(j-1)w$, their cores $C_j$ and $Z$ as in \Cref{prop:sharp-block}; the prefix and all leftover observations stay in every reference sample.
Put $\lambda=L/w$ and, for an integer $h\ge1$ with $hL<n$, $\varepsilon_h=\frac{8L}{3(n-hL)}+4^{-h}$.
Let
\[
 \phi=\min\Bigl\{1,\ 4^{-(h_0-1)}+\sum_{j=1}^b\min\Bigl\{2\sum_{k\ge1}4^{-(k-1)}\min\Bigl(1,\ln\frac{a_j-(k-1)L}{a_j-kL}\Bigr),\ \frac1{b-j}\Bigr\}\Bigr\},
\]
where the $k$-th summand is read as $1$ if $kL\ge a_j$, and $1/(b-j)=\infty$ for $j=b$.
Then
\begin{align*}
 \|Z-M_n\|_2\le{}&
 \sqrt{\tfrac{(5b-4)T_{\rm mix}}{b^2m}+15d(g)}+\frac1b
 +\sqrt{\tfrac{6T_{\rm mix}}{m}\Bigl(\varepsilon_h+\tfrac{\phi}{b}\Bigr)+12d(g)}\\
 &+\frac{2}{b}\,2^{-(h_0-1)}\sqrt{1+\tfrac{2\lambda}3+\tfrac{5\lambda^2}9}.
\end{align*}
\end{proposition}

\begin{proof}[Proof of \Cref{prop:block-burnin}]
\emph{Coupling.}
Let $Y$ be stationary and $U$ an independent i.i.d.\ uniform sequence.
Put $X_0=\varphi_0(U_0)\sim\mu$.
For $k\ge1$: if $X_{(k-1)L}=Y_{(k-1)L}$, set $X=Y$ on $[(k-1)L,n)$.
Otherwise set $X_{kL}=\kappa(X_{(k-1)L},Y_{(k-1)L},Y_{kL};U_k)$, where $\kappa(x,y,y';\cdot)$ is the conditional law of the first coordinate, given the second equal to $y'$, of a maximal coupling of $P^L(x,\cdot),P^L(y,\cdot)$, and fill the interior by the bridge kernel with randomness from $U$.
Let $K\ge1$ be the first $k$ with $X_{kL}=Y_{kL}$.
Then:
(C1) $X$ is a Markov chain with law $(P,\mu)$ and $Y$ a stationary one; given the joint past at time $(j-1)L$, each future is the chain from its current state.
(C2) $X_t=Y_t$ for $t\ge KL$, and $\Prob(K>j)\le4^{-j}$, because $\sup_{x,y}\|P^L(x,\cdot)-P^L(y,\cdot)\|_{\rm TV}\le\bar d(T_{\rm mix})^2\le(2d(T_{\rm mix}))^2\le1/4$ by submultiplicativity of $\bar d(s)=\sup_{x,y}\|P^s(x,\cdot)-P^s(y,\cdot)\|_{\rm TV}$.
(C3) $\{K\le k\}$ and, on it, $X_{[0,KL)}$ are functions of $(Y_{[0,kL]},U)$, and $U$ is independent of $Y$.

\emph{Notation.}
Let $\mathcal X,\mathcal Y$ be the sets of states seen by $X,Y$ in $[0,n)$, and $A_j,B_j$ the sets seen outside $I_j$.
Write $Z_j(X)=m^{-1}\sum_{i\in C_j}\ind\{X_i\notin A_j\}$ and $Z_j(Y)=m^{-1}\sum_{i\in C_j}\ind\{Y_i\notin B_j\}$, so $Z=b^{-1}\sum_jZ_j$, and $E_j(f)=m^{-1}\sum_{i\in C_j}(f(Y_i)-\pi f)$.
Let $D_Y(J)$ be the $\pi$-mass of the states seen by $Y$ exclusively at positions in $J$.
Call block $j$ \emph{good} if $KL<a_j$ and \emph{bad} otherwise.
Since $a_j\ge h_0L$, all blocks are good on $\{K<h_0\}$, and in general the number of bad blocks satisfies $N_{\rm bad}\le\ind\{K\ge h_0\}\bigl(1+(K-h_0)\lambda\bigr)$.
Put $E_1=\mathcal Y\setminus\mathcal X$ and $E_2=\mathcal X\setminus\mathcal Y$; then $M_n(X)-M_n(Y)=\pi(E_1)-\pi(E_2)$.
Let $Q$ be the $\pi$-mass of the states seen in $X_{[0,KL)}\cup Y_{[0,KL)}$ (positions $<n$) but at no position of $[KL,n)$, where $X=Y$.
Then $E_1,E_2$ are disjoint subsets of this set, so $\pi(E_1)+\pi(E_2)\le Q$.

\emph{Step 1: $\E Q\le\varepsilon_h$.}
If $K\le h$, each such state has a last visit, in $X$ or in $Y$, at a time $t<KL\le hL<n$ in some block $k\le K$ of length $L$.
With $A_k(X)=\sum_{t\in\text{block }k}\pi(X_t)\ind\{X_s\ne X_t,\,t<s<n\}$ and $A_k(Y)$ analogous,
$Q\le\sum_{k\le h}\ind\{K\ge k\}(A_k(X)+A_k(Y))+\ind\{K>h\}$.
The event $\{K\ge k\}$ is determined at time $(k-1)L$, so by (C1) and \Cref{lem:last-visit-mass}, $\E[\ind\{K\ge k\}A_k(X)]\le4^{-(k-1)}L/(n-hL)$, and likewise for $Y$.
Summing the geometric series gives $\E Q\le\frac{8L}{3(n-hL)}+4^{-h}$.

\emph{Step 2: decomposition and the exclusive-coverage remainder.}
For good $j$ the cores coincide ($X_i=Y_i$ on $I_j\subset[KL,n)$), and $A_j=\mathcal X_{[0,KL)}\cup R_j$, $B_j=\mathcal Y_{[0,KL)}\cup R_j$ with a common $R_j$ (states at positions in $[KL,n)\setminus I_j$).
With $D^1_j=B_j\setminus A_j$, $D^2_j=A_j\setminus B_j$ and $f_j(x)=\ind\{x\in D^1_j\}-\ind\{x\in D^2_j\}$ (for bad $j$ put $D^i_j=\varnothing$),
\[
 Z_j(X)-Z_j(Y)=\pi f_j+E_j(f_j).
\]
Now $E_1\subset D^1_j$: a state of $\mathcal Y\setminus\mathcal X$ has no occurrence in $[KL,n)$ (there $X=Y$), hence lies in $Y_{[0,KL)}\subset B_j$, and not in $A_j\subset\mathcal X$.
Likewise $E_2\subset D^2_j$.
Put $F^1_j=D^1_j\setminus E_1$ and $F^2_j=D^2_j\setminus E_2$, so that $\pi f_j=M_n(X)-M_n(Y)+\pi(F^1_j)-\pi(F^2_j)$.
A state of $F^1_j$ is seen by $X$ only inside $I_j$, hence by $Y$ inside $I_j$ and, since it lies in $B_j$, also in $Y_{[0,KL)}$, and by $Y$ nowhere else; a state of $F^2_j$ is seen by $Y$ only inside $I_j$ and by $X$ also in $X_{[0,KL)}$.
Write $G_j=E_j(f_j)$ and $\Delta_j=Z_j(X)-Z_j(Y)-(M_n(X)-M_n(Y))\in[-2,2]$.
Since $Z(Y)-M_n(Y)=\overline G+b^{-1}\sum_jD_Y(I_j)$ with $\overline G=b^{-1}\sum_jE_j(S^{(j)})$ (proof of \Cref{prop:sharp-block}), we obtain exactly
\begin{gather*}
 Z(X)-M_n(X)=\overline G+\mathcal R+\frac1b\sum_{j\ \rm bad}\Delta_j+\frac1b\sum_{j\ \rm good}G_j,\\
 \mathcal R=\frac1b\Bigl[\sum_jD_Y(I_j)+\sum_{j\ \rm good}\bigl(\pi(F^1_j)-\pi(F^2_j)\bigr)\Bigr].
\end{gather*}
We claim $0\le\mathcal R\le1/b$ pathwise.
Indeed $\pi(F^2_j)\le D_Y(I_j)$, which gives $\mathcal R\ge0$.
For the upper bound, the sets of states counted by $D_Y(I_1),\ldots,D_Y(I_b)$ and $F^1_j$ ($j$ good) are pairwise disjoint: the blocks are disjoint, and a state of $F^1_j$ is seen by $Y$ both before $KL<a_j$ and inside $I_j$, hence not exclusively inside one block; states of different $F^1_j$ are seen by $X$ only inside different blocks.
So $b\mathcal R\le\sum_jD_Y(I_j)+\sum_{j\ \rm good}\pi(F^1_j)\le1$.
The same reasoning, together with $F^1_j\cap F^2_{j'}=\varnothing$ (a state of the first lies in $Y_{[0,KL)}\setminus X_{[0,KL)}$, a state of the second in the reverse), shows
\[
 \sum_{j\ \rm good}\bigl(\pi(F^1_j)+\pi(F^2_j)\bigr)\le1 .\tag{$*$}
\]

\emph{Step 3: bad blocks.}
Since $|\Delta_j|\le2$, the bad blocks contribute at most $2N_{\rm bad}/b$ in absolute value.
The map $k\mapsto\ind\{k\ge h_0\}(1+(k-h_0)\lambda)$ is nondecreasing and $\Prob(K>j)\le4^{-j}$, so $\E N_{\rm bad}^2$ is at most its value for $K$ geometric with $\Prob(K>j)=4^{-j}$.
Then $\Prob(K\ge h_0)=4^{-(h_0-1)}$, and by memorylessness $K-h_0$ given $K\ge h_0$ has the law of a geometric variable $G$ on $\{0,1,\ldots\}$ with $\Prob(G\ge i)=4^{-i}$, so $\E G=1/3$ and $\E G^2=5/9$.
Hence $\E N_{\rm bad}^2\le4^{-(h_0-1)}(1+\frac{2\lambda}3+\frac{5\lambda^2}9)$.

\emph{Step 4: signed core scores.}
For good $j$, $f_j$ is a function of $(U,(Y_t)_{t\notin I_j})$: it uses the event $\{KL<a_j\}$ and $X_{[0,KL)}$, which by (C3) depend on $Y_{[0,KL]}$ and $U$ with $KL<a_j$, together with $Y_{[KL,n)\setminus I_j}$.
Conditionally on $U$, $Y$ is still stationary, so the signed bound of \Cref{lem:core-comparison} applies and, after averaging over $U$, $\E G_j^2\le\frac{6T_{\rm mix}}m\E\pi(|f_j|)+12d(g)$.
By Cauchy--Schwarz over $j$ and $\pi(|f_j|)=\pi(E_1)+\pi(E_2)+\pi(F^1_j)+\pi(F^2_j)$ for good $j$,
\[
 \Bigl\|\frac1b\sum_{j\ \rm good}G_j\Bigr\|_2^2\le\frac1b\sum_j\E G_j^2
 \le\frac{6T_{\rm mix}}m\,\E\Bigl[Q+\frac1b\sum_{j\ \rm good}\bigl(\pi(F^1_j)+\pi(F^2_j)\bigr)\Bigr]+12d(g).
\]
No cross terms between different blocks are needed.

\emph{Step 5: $\E\sum_{j\ \rm good}(\pi(F^1_j)+\pi(F^2_j))\le\phi$.}
By~$(*)$ the left side is at most $1$, and the event $\{K\ge h_0\}$ has probability at most $4^{-(h_0-1)}$ and contributes at most that much.
On $\{K<h_0\}$ fix $j$; we give two bounds for $\E[\pi(F^1_j)+\pi(F^2_j);K<h_0]$.
(a)~The states of $F^1_j\cup F^2_j$ are seen by $Y$ only inside $I_j$ and, for $F^1_j$, in $Y_{[0,KL)}$; so their last $Y$-visit lies in $I_j$.
By \Cref{lem:last-visit-mass}, their expected mass is at most $\sum_{t\in I_j}\frac1{n-t}\le\frac w{(b-j)w+1}<\frac1{b-j}$.
(b)~A state of $F^1_j$ has its last $Y$-visit before $a_j$ at some $t<KL$, in a block $k\le K$ of length $L$.
Let $A_{j,k}=\sum_{t\in\text{block }k}\pi(Y_t)\ind\{Y_s\ne Y_t,\,t<s<a_j\}\le1$.
As $\{K\ge k\}$ is decided at time $(k-1)L$, (C1) and \Cref{lem:last-visit-mass} give $\E[\ind\{K\ge k\}A_{j,k}]\le4^{-(k-1)}\min\{1,\sum_{t\in\text{block }k}\frac1{a_j-t}\}$, and $\sum_t\frac1{a_j-t}\le\ln\frac{a_j-(k-1)L}{a_j-kL}$ for $kL<a_j$.
The same holds for $F^2_j$ with $X$ in place of $Y$, because a state of $F^2_j$ has its last $X$-visit before $a_j$ before $KL$.
Summing over $k$ and $i=1,2$ gives the first alternative in $\phi$; the terms with $kL\ge a_j$ are not needed on $\{K<h_0\}$ and only enlarge $\phi$.
Summing over $j$ proves the claim.

\emph{Step 6.}
By Steps 1, 4, 5, $\|b^{-1}\sum_{j\ \rm good}G_j\|_2^2\le\frac{6T_{\rm mix}}m(\varepsilon_h+\phi/b)+12d(g)$.
By \Cref{prop:sharp-block} and its proof, $\|\overline G\|_2^2\le\frac{(5b-4)T_{\rm mix}}{b^2m}+(15-\frac{12}b)d(g)$; the proof uses only the core comparison and the exclusive-coverage budgets, so it holds for blocks placed after a prefix.
Minkowski's inequality with $\mathcal R\le1/b$ and Step 3 gives the claim.
\end{proof}

\begin{proof}[Proof of \Cref{thm:estimator-unified}]
For $r<320$, $1/4<80/r$.
Let $r\ge320$ and write $c=\lceil\log_2r\rceil$, so that $b\ge7$, $g=T_{\rm mix}(c+2)$ and $d(g)\le2^{-(c+3)}\le1/(8r)$ by $d(kT_{\rm mix})\le2^{-(k+1)}$.
Apply \Cref{prop:block-burnin} with $h_0=6$ (so $h_0L=12T_{\rm mix}$ is the discarded prefix) and the best $h$.
Since $w\ge T_{\rm mix}\bigl((r-12)/b-1\bigr)$, we have $m\ge T_{\rm mix}(r-\kappa)/b$ with $\kappa=12+b(2c+5)$ and $a_j\ge T_{\rm mix}\bigl(12+(j-1)((r-12)/b-1)\bigr)$; as $\phi$ is nonincreasing in the $a_j$, the bound of the proposition is dominated by an expression in $r$ alone, the same for every $T_{\rm mix}\ge1$.
On an interval of $r$ on which $b$ and $c$ are constant, $rT_{\rm mix}/m\le br/(r-\kappa)$, $\varepsilon_h$, $\phi$ and $\lambda$ are nonincreasing in $r$, while $\sqrt r/b$ and $r\,d(g)\le r2^{-(c+3)}$ are nondecreasing.
Bounding each term of $\sqrt r\,\|Z-M_n\|_2$ at its worse endpoint, after cutting every such interval into equal pieces, gives the following bounds on $r\|Z-M_n\|_2^2$ (finite computation, script \texttt{src/check\_unified\_constant.py}):
\begin{center}
\begin{tabular}{lc}
\toprule
Range of $r$ & Bound\\
\midrule
$[320,\,2\cdot10^4]$ (100 pieces per interval) & $78.8$\\
$[2\cdot10^4,\,10^6]$ (10 pieces per interval) & $46.3$\\
$[10^6,\infty)$, crude ($\phi\le1$) & $65.1$\\
\bottomrule
\end{tabular}
\end{center}
The maximum occurs at $r=320$ ($b=7$, $c=9$), where $\sqrt r$ times the four terms of the proposition is at most $3.289+2.559+2.865+0.162$.
For $r\ge10^6$ take $h=\lceil\log_4r\rceil$: then $b\ge0.399\sqrt r$, $\kappa/r\le0.0188$ (decreasing in $r$), $b\,\varepsilon_h\le0.0026$ and $\lambda\le10^{-3}$, so $\sqrt r$ times the four terms is at most $2.640+2.507+2.763+0.157=8.067$, and $8.067^2<65.1$.
\end{proof}

\section{Summary of explicit constants}\label{app:consts}

The main text uses $\lesssim$ for universal constants; the explicit values proved here are:
\begin{itemize}
\item Exclusive-coverage budget (\Cref{lem:excl-cov}): $c_*=1/(1-e^{-1/2})<2.55$.
\item Stationary variance (\Cref{thm:logfree}): take $a(k)=4^k$ and $\ell=2\bar t$, so $\delta=\bar d(\ell)\le\frac1{16}$ and $\Prob(\tau^{\rm merge}_{x,y}\ge k)\le\delta^{k-2}$.
Then $\sup\E\,a(\tau^{\rm merge}_{x,y})\le\sum_{k\ge2}4^k\frac{15}{16}16^{-(k-2)}=20$ and $\sum_{k\ge2}k^2/4^k=\frac{53}{108}$, hence
\[
\Var(M_n)\le c_*\frac{2\bar t}n\cdot20\cdot\frac{53}{108}=\frac{530}{27}\,c_*\frac{\bar t}n<50\,\frac{\bar t}n .
\]
\item Remark (numerical, not used): the log-form budget $\sum_jE\,C(T_{j:j+k-1})^2\le k\min\{1,-2\ln(1-k\ell/n)\}$ (from $\sum_{d<r}\frac1{n-d}\le\ln\frac n{n-r}$) with weights $a(k)=(11/2)^k$ suggests a constant near $37$ in $\Var(M_n)\lesssim\bar t/n$; a grid check gives $37.1$, but we do not prove it for all $n$.
\item Arbitrary-start variance (\Cref{cor:logfree-arbitrary}): $(\sqrt{50}+\sqrt{19/3})^2<92$, so $\Var_\mu(M_n)<92\,\bar t/n$.
\item Stationary estimator (\Cref{prop:sharp-block}): $\E\overline G^2\le\frac{(5b-4)T_{\rm mix}}{b^2m}+(15-\frac{12}b)\,d(g)$ for the mean square of the averaged centered score, hence $\E(Z-M_n)^2\le\bigl(\sqrt{\frac{(5b-4)T_{\rm mix}}{b^2m}+(15-\frac{12}b)\,d(g)}+\frac1b\bigr)^2$; parameters of \Cref{cor:optimal-mse} as in its proof.
\item Arbitrary-start estimator: parameters and constant $80$ in \Cref{app:proofs5}.
\end{itemize}

\bibliographystyle{plain}
\bibliography{refs}

@article{Griffeath,
  author  = {Griffeath, D.},
  title   = {A maximal coupling for {M}arkov chains},
  journal = {Z. Wahrsch. Verw. Gebiete},
  volume  = {31},
  number  = {2},
  pages   = {95--106},
  year    = {1975}
}

@book{LPW,
  author    = {Levin, D. A. and Peres, Y.},
  title     = {Markov Chains and Mixing Times},
  note      = {With contributions by E. L. Wilmer},
  edition   = {2},
  publisher = {American Mathematical Society},
  address   = {Providence, RI},
  year      = {2017}
}

@article{WingIt,
  author  = {Pananjady, A. and Muthukumar, V. and Thangaraj, A.},
  title   = {Just {W}ing It: near-optimal estimation of missing mass in a {M}arkovian sequence},
  journal = {J. Mach. Learn. Res.},
  volume  = {25},
  number  = {312},
  pages   = {1--43},
  year    = {2024}
}

@inproceedings{Sticky,
  author    = {Chandra, P. and Thangaraj, A. and Rajaraman, N.},
  title     = {Missing mass estimation from sticky channels},
  booktitle = {IEEE International Symposium on Information Theory (ISIT)},
  pages     = {910--915},
  note      = {arXiv:2202.02772},
  year      = {2022}
}

@article{Good,
  author  = {Good, I. J.},
  title   = {The population frequencies of species and the estimation of population parameters},
  journal = {Biometrika},
  volume  = {40},
  number  = {3/4},
  pages   = {237--264},
  year    = {1953}
}

@article{McAllesterOrtiz,
  author  = {McAllester, D. and Ortiz, L.},
  title   = {Concentration inequalities for the missing mass and for histogram rule error},
  journal = {J. Mach. Learn. Res.},
  volume  = {4},
  pages   = {895--911},
  year    = {2003}
}

@article{BerendKontorovich,
  author  = {Berend, D. and Kontorovich, A.},
  title   = {On the concentration of the missing mass},
  journal = {Electron. Commun. Probab.},
  volume  = {18},
  number  = {3},
  pages   = {1--7},
  year    = {2013}
}

@article{BenHamou,
  author  = {Ben-Hamou, A. and Boucheron, S. and Ohannessian, M. I.},
  title   = {Concentration inequalities in the infinite urn scheme for occupancy counts and the missing mass, with applications},
  journal = {Bernoulli},
  volume  = {23},
  number  = {1},
  pages   = {249--287},
  year    = {2017}
}

@inproceedings{OrlitskySuresh,
  author    = {Orlitsky, A. and Suresh, A. T.},
  title     = {Competitive distribution estimation: why is {G}ood-{T}uring good},
  booktitle = {Advances in Neural Information Processing Systems 28},
  pages     = {2143--2151},
  year      = {2015}
}

@inproceedings{KalaiVempala,
  author    = {Kalai, A. T. and Vempala, S. S.},
  title     = {Calibrated language models must hallucinate},
  booktitle = {Proc. 56th Annual ACM Symposium on Theory of Computing (STOC)},
  pages     = {160--171},
  note      = {arXiv:2311.14648},
  year      = {2024}
}

@article{Paulin,
  author  = {Paulin, D.},
  title   = {Concentration inequalities for {M}arkov chains by {M}arton couplings and spectral methods},
  journal = {Electron. J. Probab.},
  volume  = {20},
  number  = {79},
  pages   = {1--32},
  year    = {2015}
}

@misc{Skorski20,
  author = {Skorski, M.},
  title  = {Revisiting concentration of missing mass},
  note   = {arXiv:2005.10018},
  year   = {2020}
}

@misc{Skorski21,
  author = {Skorski, M.},
  title  = {On missing mass variance},
  note   = {arXiv:2104.07028},
  year   = {2021}
}

\end{document}